\documentclass[10pt,twocolumn,letterpaper]{article}

\usepackage[pagenumbers]{cvpr} 

\usepackage{float} 

\definecolor{cvprblue}{rgb}{0.21,0.49,0.74}
\usepackage[pagebackref,breaklinks,colorlinks,allcolors=cvprblue]{hyperref}

\usepackage[ruled,vlined,linesnumbered]{algorithm2e}

\SetCommentSty{cmtsty}
\SetKwComment{Comment}{$\triangleright$\ }{}
\SetKwComment{Stage}{}{}
\SetKwInput{KwPar}{Params}
\SetKwFunction{DPT}{DPT}
\SetKwFunction{SIFT}{SIFT}
\SetKwFunction{Create}{GraphCreate}
\SetKwFunction{Connect}{GraphConnect}
\SetKwFunction{Filter}{GraphFilter}
\SetKwFunction{Score}{Dist}
\SetKwFunction{RelativePose}{RelPose}
\SetKwFunction{Dijkstra}{Dijkstra}
\SetKwFunction{Match}{Match}
\SetKwFunction{Edges}{Edges}
\SetKwFunction{Nodes}{Nodes}

\newcommand{\paragraphni}[1]{\par\vspace{0.3em}\noindent\textbf{#1}\hspace{0.5em}}

\def\confName{CVPR}
\def\confYear{2027}

\title{Navigate on the Fly: Efficient Graph-Based Visual Navigation in Complex Scenes from Monocular Video Without a Map}

\author{Mihai Cristian P\^irvu\textsuperscript{1} \quad Sebastian Mocanu\textsuperscript{1} \quad Marius Leordeanu\textsuperscript{1, 2, 3} \\
\textsuperscript{1}National University of Science and Technology POLITEHNICA Bucharest, Romania \\
\textsuperscript{2}Institute of Mathematics "Simion Stoilow" of the Romanian Academy, Romania \\
\textsuperscript{3}NORCE Norwegian Research Center, Norway \\
{\scriptsize\ttfamily\ \{mihaicristianpirvu, sebastian.mocanu31, leordeanu\}@gmail.com}
}

\begin{document}
\maketitle

\begin{abstract}
We present a low-cost, graph-based, vision-only navigation method for complex real-world environments, requiring neither GPS, maps, nor 3D reconstruction. Nodes are keyframes (1-2 fps in recorded videos), while edges encode relative 3D pose changes (translation and rotation), estimated by a fast, accurate neuro-analytical method based on image-based visual servoing (IBVS) that combines keypoint matching with modern monocular depth estimation. Once the graph is constructed in as little as linear time in the number of nodes, navigation from any novel viewpoint to a target node proceeds in two fast steps, resulting in previously unseen but better 3D trajectories that optimally connect existing nodes: 1) matching the initial view to its closest node using image embeddings and estimating the required 3D motion via IBVS; 2) finding the shortest graph path to the target (e.g., using Dijkstra's algorithm) and following the precomputed edge motions until the target is visible. Deviations are adjusted on the fly using the same efficient IBVS-based approach.

We evaluate our method on four novel drone flights through highly complex, labyrinthine environments, comparing it against classical appearance-only epipolar methods and modern 3D reconstruction and SLAM approaches. Our method achieves good path optimality at substantially lower computational and memory costs, while maintaining a high level of safety (lower estimated collision rates).
\end{abstract}

\footnote{Project website: \url{https://spacetime-vision-robotics-laboratory.github.io/navigate-on-the-fly/}}

\section{Introduction}
\label{sec:intro}

The ability to navigate through complex environments using only monocular vision is a challenging and important robotics problem. There are numerous situations where relying on GPS is not possible (e.g., mountainous areas, forests, caves, underwater etc.)~\cite{gyagenda2022review}. Our method works without creating an explicit 3D global reconstruction of the scene. While these methods are useful for a global understanding of the scene, they also come with limitations, such as 3D mesh errors caused by data inconsistencies in the loop closure step, as well as the cubic complexity required to construct the model. We posit that full 3D reconstruction can be replaced with pairwise relationships between key frames using only visual cues from, for example, a recorded video in a scene. These links are combined and together form a graph of views. Once a graph is computed, classical algorithms such as Dijkstra's shortest path \cite{dijkstra1959note} can be applied to navigate from any node to another. Our intuition is that this local-to-global approach using a graph is both sufficient and more efficient for navigation compared to pure global methods. Moreover, this method resembles the human memory and navigation process, storing only key information about a particular area and always navigating from a current known location to the next known one.

\begin{figure}[ht!]
	\centering
	\includegraphics[width=1\linewidth]{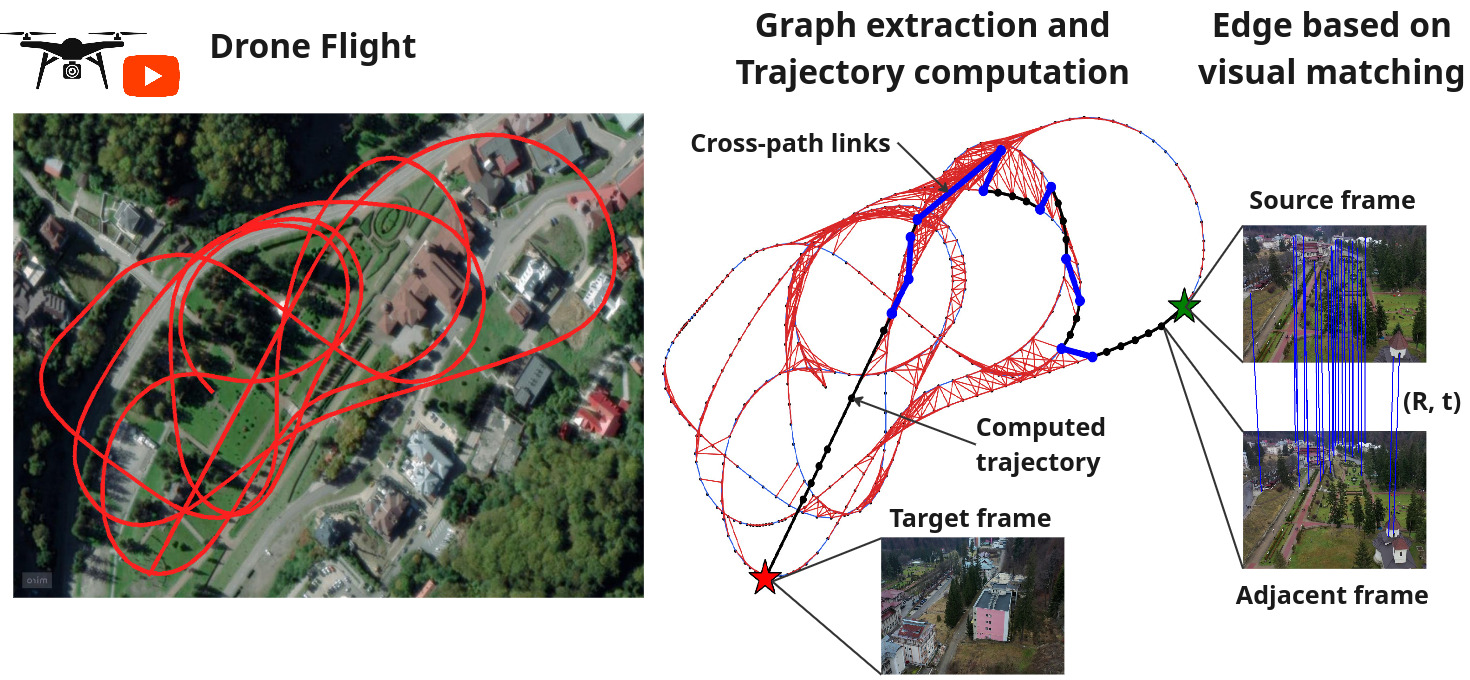}
	\caption{The overview of our approach. We start from a simple UAV video with no additional information. Based on it, we export a graph where each node is a frame from the video. To minimize the cost, we do node-level sparsification. Edges are decided through image matching techniques and contain relative pose information as well as IBVS velocities for navigation. After the graph is constructed, we can compute trajectories between any arbitrary two nodes. We support online inference, where the source or target image can be external through image registration.}
	\label{fig:main-figure}
\end{figure}

We present the overview of our method in Figure \ref{fig:main-figure}. While our experiments focus on outdoor recorded UAV flights, the same algorithm applies unchanged indoors.

In this graph, edges represent reachable views. Naturally, if the data comes from a video, the sequential views are reachable as they represent the original trajectory. However, we also create novel edges between cross-path views based on image matching techniques, such as SIFT descriptors \cite{lowe2004distinctive}. Each such edge stores relative pose based on various methods, such as Image-Based Visual Servoing \cite{espiau1992tra} or point cloud matching \cite{umeyama1991least}. At test time, the optimal path to a destination is the shortest path in the visual graph.

In short, \textbf{the main elements of our contribution} are: \textbf{1)} A fast and low-memory vision-only graph-based solution, using only frame-keypoints and 6-DoF motion (rotation and translation) information on the edges. The graph is computed only from the frames of a video. \textbf{2)} We show that creating an explicit global 3D model of the scene is not mandatory for the task of trajectory estimation, which simplifies the process and reduces the heavy construction cost and risk of failure in complex scenes. \textbf{3)} We propose an evaluation protocol when GPS data is available, which gives us metric errors for the resulting graphs as well as any computed trajectories. \textbf{4)} Our method requires only two modular components: a pre-trained monocular depth model and an image keypoints-based matcher. Using off-the-shelf real-time solutions enables our method to be deployed on small size UAVs and robots for trajectory computation and homing. Once the graph is constructed, our method is perfectly suited for acting in real time in complex environments, as all inference is done through Dijkstra's algorithm, which is very fast. \textbf{5)} We test our method in the context of small UAVs, and show that our approach is able to provide good and competitive navigation solutions, even when compared to global 3D reconstruction-based approaches.

\section{Related Work}
\label{sec:related-work}

\paragraphni{GPS-free local planning and navigation.} This has been a longstanding area of research, most notably for ground vehicles and robots. The work of \cite{segvic2009cviu} uses a graph-based vision-only method on urban roads, while \cite{fraundorfer2007iros,booij2007icra} build a graph map for localization and planning through image matching and epipolar geometry. In \cite{diosi2011tits} they reconstruct local 3D geometry between neighboring reference images for feature prediction, while also providing a simple robot controller. In \cite{krajnik2010jfr,krajnik2018iros} a ground robot is driven by steering only its yaw angle from local SURF features, together with a proof that their trajectories do not diverge. Closest to us in data, \cite{airinei2025inside} also build a graph over real videos for GPS-free navigation, with intersections as nodes and the recorded corridor segments as edges, and plan over it by shortest path; their graph, however, recombines video segments into synthetic training paths for a learned direction classifier, which is what navigates at test time. We build such a graph from real UAV videos, and our edges also store instantaneous velocities that a real simulated controller can follow. We compare against \cite{booij2007icra}, where our method can be seen as its continuation, where modern monocular depth stores better local 3D information in the graph of views.

\paragraphni{Map or 3D-based global planning and navigation.} These methods first build an explicit 3D model of the environment and then search it with a separate planner \cite{lavalle1998rapidly}. Feature-based Simultaneous Localization and Mapping (SLAM) reconstructs a metric map and localizes new frames inside it~\cite{campos2021orb}, on top of the Structure from Motion (SfM) from \cite{schonberger2016structure}. More recent work replaces that model with a neural radiance field \cite{adamkiewicz2022ral} or a Gaussian-splatting map~\cite{chen2025tro}, planning trajectories directly through it. Explicit SfM~\cite{schonberger2016structure} and feature-based SLAM~\cite{campos2021orb} methods recover camera poses together with a sparse point cloud through global bundle adjustment. A query frame is then registered by retrieving candidate images with a global descriptor~\cite{arandjelovic2016netvlad}, matching local features inside them~\cite{detone2018superpoint,sarlin2020superglue} and solving for a 6-DoF pose, e.g., by PnP~\cite{sarlin2019coarse}. We compare against 3D global-based planning methods, such as RRT-Connect \cite{kuffner2000rrt} and PRM \cite{kavraki1996prm}, run on a reconstruction of each scene from GLOMAP \cite{pan2024glomap} and COLMAP multi-view stereo \cite{schonberger2016structure,schonberger2016pixelwise}.

\paragraphni{Visual-based modalities.} IBVS drives a camera towards a target view through image features and the interaction matrix~\cite{espiau1992tra,chaumette2006visual}, which requires the depth of every feature. We obtain it from DPT~\cite{ranftl2021vision}, while newer models give sharper~\cite{yang2024depth} or video-consistent~\cite{chou2025flashdepth} monocular depth. SIFT~\cite{lowe2004distinctive} can be replaced by a learned detector and descriptor~\cite{detone2018superpoint} with a neural matcher~\cite{sarlin2020superglue}, more robust to appearance and viewpoint change, or by keypoint-free matching~\cite{sun2021loftr}. The displacement of features alone gives a turning direction (e.g., yaw angle), which is less sensitive to errors~\cite{chen2009tro,krajnik2018iros}. Relative pose can also be obtained from corresponding 3D points in closed form~\cite{kabsch1976,umeyama1991least,besl1992icp} or from epipolar geometry with no depth at all~\cite{nister2004tpami}.

\section{Graph-Based Visual Navigation}
\label{sec:vgn}

In this section we present our method in Algorithm \ref{alg:method}.

\begin{algorithm}[ht!]
\caption{Visual graph creation and inference}\label{alg:method}
\DontPrintSemicolon
\KwIn{video $RGB_{1:n}$, GPS $xyz_{1:n}$ (optional)}
\KwPar{matching $\theta_m$, filtering $\theta_f$, $k$}
\Stage{\textbf{\textcolor{black}{Dataset: Per-frame modalities}}}
$D_{i\in1,\dots,n} \gets RGB_i,\ \DPT(RGB_i),\ \SIFT(RGB_i)$ \\
\Stage{\textbf{\textcolor{black}{Graph construction. Edges compute IBVS, Umeyama etc.}}}
$G_{s} \gets \Create(D, k, \theta_m)$ \Comment*[r]{sparse nodes}
$G_{c} \gets \Connect(G_{s}, D, \theta_m)$ \Comment*[r]{$n^2$ pairs}
$G \gets \Filter(G_{c}, \theta_f)$ \Comment*[r]{depth thr, min.\ matches}
\Stage{\textbf{\textcolor{black}{Optional score against GPS}}}
\ForEach{$(l, r) \in \Edges(G)$}{
  $(R, t) \gets \RelativePose(l, r)$ \Comment*[r]{IBVS, Umeyama}
  $s_{lr} \gets \Score(xyz_l, xyz_r, R, t)$ \Comment*[r]{per-edge metric}
}
\Stage{\textbf{\textcolor{black}{Inference: Compute trajectories. Online step for new frames.}}}
$\tau \gets \Dijkstra(G, v_s, v_t)$ \Comment*[r]{offline: source $\rightarrow$ target}
$v_q \gets \Match\big(\Nodes, I_{q}, \DPT(I_q), \SIFT(I_q), \theta_m\big)$\;
$\tau_{\text{on}} \gets \Dijkstra(G, v_q, v_t)$ \Comment*[r]{online: query $\rightarrow$ target}
\end{algorithm}

We start from a raw video and, optionally, GPS used only for evaluation. For every frame we compute SIFT keypoints~\cite{lowe2004distinctive} and DPT monocular depth~\cite{ranftl2021vision}. We run the sparsification step (the $k$ parameter) telling us how many frames to skip at most.  At $k=1$, we'd just use the entire video which is wasteful. In our experiments we set $k \in \{30, 60\}$ - a frame every 1$\sim$2 seconds. Using this value, we create the sparse graph $G_s$ where each node is a frame, and an edge means two reachable frames $t \rightarrow t+k$ in the scene. If the starting edge $(t, t+k)$ doesn't satisfy the minimum amount of keypoints ($\theta_m$), we recursively run for $(t, t+k/2)$ until $k=1$. From this sparse graph, we connect new edges by running an $O(n^2\cdot kp^2)$ image-matching process across all the $(i, j), j>i$ pairs in the graph and for all their SIFT keypoints, resulting in $G_c$. This is the most costly operation of our process, however this is what enables cross-path links (see Figure \ref{fig:main-figure}).  For each edge in the graph we compute all relevant metadata used later in experiments, so we pay the quadratic cost just once: 1) IBVS instantaneous velocities: $V = (v_x, v_y, v_z, \omega_x, \omega_y, \omega_z)$. 2) Umeyama point cloud matching algorithm, resulting in a relative pose $(R, t)$. 3) Epipolar-based method of \cite{booij2007icra}, giving us a proxy for distances based only on the number of keypoints. We also add GPS-based metadata used later for evaluation, however the method doesn't rely on it. Our graph is also bidirectional, and all $(j, i)$ pairs' data is done by reversing the forward edge operation (e.g. $(R,t) \rightarrow (R^\top, -R^\top t)$).

From this fully-connected graph, we run a filtering step based on each method's thresholds, e.g. for Umeyama, we set a limit of a minimum of 9 matches (with 8 being required for the Essential matrix). We describe the actual thresholds used for each method in the Experiments section.

We then run Dijkstra on each filtered graph. Each method uses its own method for computing an edge weight, and GPS positions aren't used. For our IBVS-based graph, the weight is the norm of the linear velocity $||v||$. For Umeyama, the weight is the norm of the translation $||t||$, while for the Epipolar \cite{booij2007icra}, we use their $\frac{\min(\#Kps_i, \#Kps_j)}{\# inliers}$ based on the number of keypoints of both images and the number of epipolar matches (inliers) after a RANSAC fit.

\paragraphni{Complexity Analysis.}
Let $n$ be the number of frames.  Sparsification step runs at most $\log_2 k_{\max}$ halving attempts per node, $O(n \cdot \log k_{\max} \cdot kp^2)$. The quadratic connection step has a complexity of $O(n^2 \cdot kp^2)$. We also experiment with image embeddings as a fast pre-filtering step, reducing the cost to $O(n^2) + O(n'^2kp^2)$, where $n'$ is the fraction of frames after pre-filtering. This reduces the time by one order of magnitude on our experiments, with just a 5$\sim$10\% performance hit. After the graph is done, we store $O(n \cdot kp)$ descriptors, with $kp \le 500$ and $O(n)$ depth maps. A query frame registers by matching against every node, $O(n \cdot kp^2)$, plus Dijkstra, $O(|E| + n \cdot \log n)$.

A reconstruction-based pipeline such as GLOMAP~\cite{pan2024glomap} is costlier. It matches each of the $n$ images with $r$ neighbors, $O(n \cdot r \cdot kp^2 \cdot d')$ with $kp = 4096$ keypoints. Then estimates all camera rotations by averaging, jointly solves for camera and point positions, and refines them with global bundle adjustment. Each solve is a least-squares problem over the $n$ cameras and $P$ 3D points, cubic in the number of frames: $O(P + n^3)$. The map is $O(P)$ points plus $O(n \cdot kp \cdot d')$ features, a query needs $r$ matchings plus RANSAC-PnP and planning adds an $O(P)$ voxelization and a sampling-based search: $O(M \cdot \log M + M \cdot q)$ segment checks for a PRM with $M$ samples and $q$ neighbors.

\section{Experiments}

\subsection{Methodology and data}
\label{subsec:methodology-and-data}

\begin{table}[ht!]
\centering
\small
\setlength{\tabcolsep}{3.5pt}
\resizebox{\linewidth}{!}{%
\begin{tabular}{lcccc}
\toprule
Scene & \#Frames & \begin{tabular}{@{}c@{}}Size flown\\[-2pt][m$\times$m$\times$m]\end{tabular} & \begin{tabular}{@{}c@{}}Speed\\[-2pt][m/s]\end{tabular} & \#Nodes \\
\midrule
Campus-1    & 15614 & $72{\times}30{\times}10$  & 1.9 & 832  \\
Campus-2    & 16769 & $140{\times}79{\times}8$  & 2.9 & 944  \\
Resort-1  & 16931 & $62{\times}44{\times}5$   & 1.5 & 1030 \\
Resort-2  & 12111 & $152{\times}86{\times}15$ & 2.5 & 461  \\
\bottomrule
\end{tabular}
}
\caption{The four scenes. Size is the length $\times$ width of the smallest horizontal rectangle around the GPS track $\times$ its altitude range. Speed is the length of the GPS track divided by the video duration. Nodes are the frames kept after pruning.}
\label{tab:data}
\end{table}

We run Algorithm \ref{alg:method} using multiple methods and thresholding configurations, notably IBVS \cite{espiau1992tra}, Umeyama \cite{umeyama1991least}, Epipolar \cite{booij2007icra} and RoMa \cite{edstedt2024roma}. We refer to them as such in the next tables, each with its own edge weight from Section \ref{sec:vgn}. Notably, the Epipolar weight only uses appearance-based cues: the number of keypoints of the two frames and the epipolar constraints. We show later that this approach is suboptimal, and that unscaled monocular depth greatly helps with 3D understanding, even in a pairwise, image-to-image manner. For IBVS, we compute the twist $V=(v, \omega)$, representing the instantaneous velocity between the two frames. From $(v, \omega)$ we recover a relative pose through $t = v \odot dt$ and $R = \exp(\mathrm{skew}(\omega) \odot dt)$, where $\mathrm{skew}(\omega)$ is the skew-symmetric matrix of the angular velocity $\omega$ and $\exp$ is the matrix exponential. The rotation can be retrieved in closed form through Rodrigues' formula \cite{corke2023robotics}. For IBVS, we put a cap on the IBVS-estimated distance at the 60th percentile over each scene and allow a minimum of 9 matches (the epipolar fit needs at least 8, IBVS at least 3). For Umeyama, the only threshold is a minimum of 9 matches. For Epipolar, we follow the original work and keep an edge if $S_{ij} = \#inliers / \min(\#Kps_i, \#Kps_j) \ge 0.05$. Every frame is capped at 500 SIFT keypoints. Finally, RoMa is a dense neural matcher built on DINOv2 \cite{oquab2024dinov2} which outputs a relative pose from two RGB images.

\begin{figure}[ht!]
    \centering
    \includegraphics[width=0.75\linewidth]{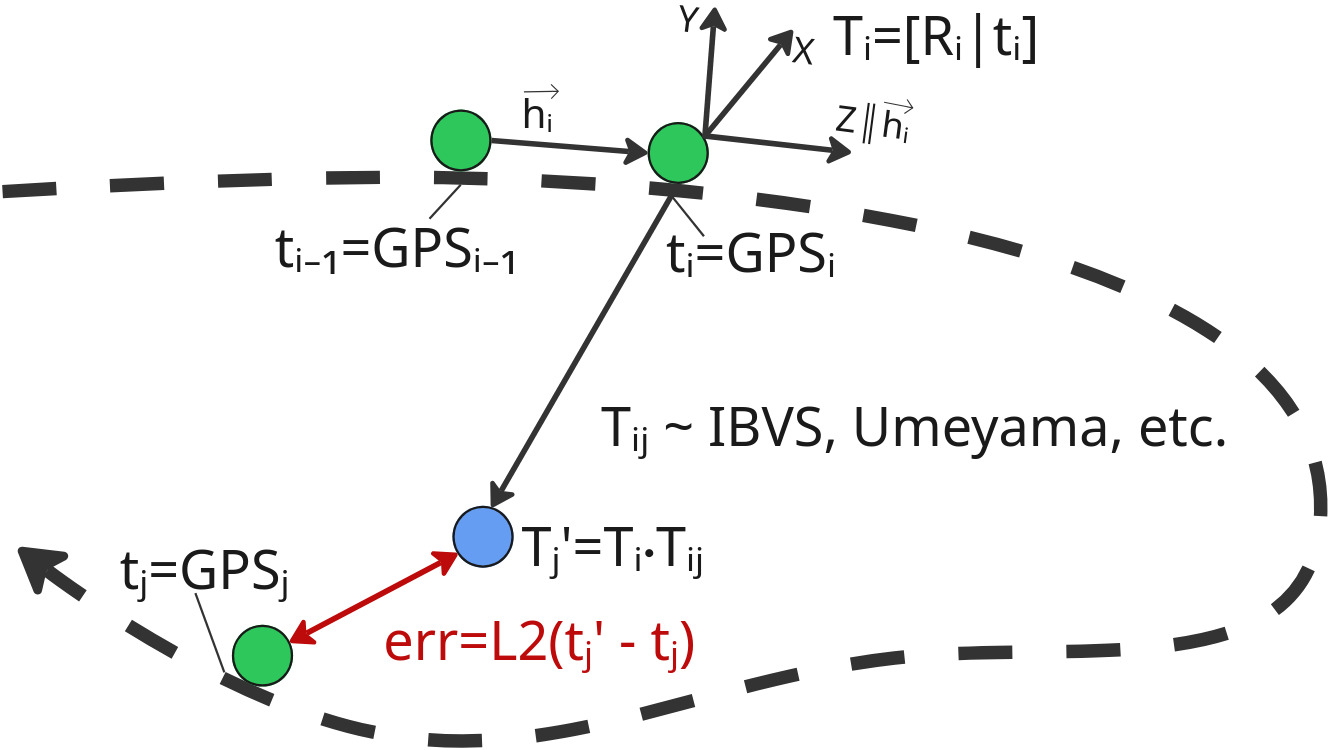}
    \caption{Edge-level error using GPS as ground truth.}
    \label{fig:edge-traj-level-error-vs-gps}
\end{figure}

\paragraphni{Evaluation method and metrics.} 
We measure errors at edge and trajectory level, with GPS as ground truth. Each edge is converted into a relative pose $(R, t)$ which is impossible for Epipolar since it has no notion of 3D space, and scored as in Figure~\ref{fig:edge-traj-level-error-vs-gps}.

For an edge between nodes $i$ and $j$ (green), we apply its relative pose $T_{ij}=[R_{ij}|t_{ij}]$ to node $i$ and compare where it lands (blue node $j'$) with the GPS position of $j$. The pose of $i$ is $T_i=[R_i|GPS_i]$, where $GPS_i$ is projected to a metric XYZ frame centered on the scene, and $R_i$ follows from two cross products of the heading $\vec{h_i} = GPS_{i} - GPS_{i-1}$ and $\vec{up}=(0, 1, 0)$~\cite{hartley2004multiple}. The error is $err=\|t_j^{'} - GPS_j\|_2$, with $t_j^{'}$ the translation of $T_j^{'} = T_i \cdot T_{ij}$.

Section \ref{subsec:edge-level-results} applies this error directly to the poses of IBVS, Umeyama and RoMa. For trajectories, in Section~\ref{subsec:trajectory-level-results}, we compute edge errors with the IBVS twist only and prune cross-path edges with an error above 5 m before running Dijkstra. We report the GPS length of the planned path (sum of the GPS distances of its edges), averaged over all (source, target) pairs, and its optimality through Success weighted by Path Length (SPL)~\cite{anderson2018evaluation}: per pair, SPL@$M$ is 0 if any edge of the path has an error above $M$ meters, and otherwise the straight-line GPS distance between source and target divided by the GPS length of the path.

\paragraphni{Durations.} Results per scene are in Table \ref{tab:construction-time}.

\begin{table}[ht!]
\centering
\small
\resizebox{\linewidth}{!}{%
\begin{tabular}{lcccc}
\toprule
Scene & \begin{tabular}{@{}c@{}}Graph\\[-2pt]$O(n^2\cdot kp^2)$\end{tabular} & \begin{tabular}{@{}c@{}}Graph (fast)\\[-2pt]$O(n^2 + n'^2\cdot kp^2)$\end{tabular} & \begin{tabular}{@{}c@{}}Point cloud (PC)\\[-2pt]$O(n\cdot kp^2 + n^3)$\end{tabular} & \begin{tabular}{@{}c@{}}Mesh from PC\\[-2pt]$O(n\cdot HW)$\end{tabular} \\
\midrule
Campus-1  & 49 & 11 & 11 & 48 \\
Campus-2  & 62 & 13 & 12 & 54 \\
Resort-1  & 75 & 9  & 14 & 63 \\
Resort-2  & 15 & 5  & 6  & 29 \\
\midrule
Average   & 50.4 & 9.6 & 10.8 & 48.5 \\
\bottomrule
\end{tabular}
}
\caption{Methods time in minutes, per scene. Graph: connecting every pair of nodes; each scene is run alone on a CPU with 50 computing threads. Graph (fast): the graph + DINOv2 image embeddings skipping the pairs below a cosine similarity of 0.8 (Figure \ref{fig:embeddings-vs-full-connect}). Point cloud: the sparse 3D reconstruction of Section \ref{subsec:trajectory-level-results} (GLOMAP) on an NVIDIA RTX 4090 GPU. Mesh: (COLMAP) built on top of the point cloud to judge and visualize paths.}
\label{tab:construction-time}
\end{table}

We put the complexity of the algorithms in parentheses as it reflects the true cost of each method. Our implementation is less optimized than the state of the art COLMAP. We match the point cloud numbers using image embeddings while maintaining a quadratic complexity, and not cubic.

\subsection{Edge-level results}
\label{subsec:edge-level-results}


Table~\ref{tab:edge-level} compares the relative poses of IBVS which is converted from its velocities, Umeyama and RoMa against GPS.

\begin{table}[ht!]
\centering
\small
\setlength{\tabcolsep}{4pt}
\resizebox{\linewidth}{!}{%
\begin{tabular}{lcl|cccc}
\toprule
Method & Time / pair & Edge Error & Campus-1 & Campus-2 & Resort-1 & Resort-2 \\
\midrule
Umeyama & \textcolor{green!60!black}{60ms} & In-path    & 5.76  & 12.51 & 3.31 & 11.41 \\
        &            & Cross-path & 11.74 & 15.08 & 4.54 & 18.96 \\
\midrule
IBVS    & \textcolor{green!60!black}{60ms} & In-path    & \underline{1.13} & \underline{1.34} & \underline{0.78} & \underline{1.74} \\
        &            & Cross-path & \underline{3.03} & \underline{3.58} & \underline{1.31} & \underline{2.59} \\
\midrule
RoMa    & 600ms [GPU] & In-path    & \textbf{0.59} & \textbf{0.71} & \textbf{0.48} & \textbf{1.36} \\
        & \textcolor{red!70!black}{3min} [CPU]   & Cross-path & \textbf{2.10} & \textbf{2.07} & \textbf{1.01} & \textbf{2.18} \\
\bottomrule
\end{tabular}
}
\caption{Edge-level error in meters of the relative pose $(R, t)$ of each edge. In-path edges follow the video ($t \rightarrow t+k$) and are expected to have smaller errors; cross-path edges (Fig.~\ref{fig:main-figure}, blue/red lines) are the novel edges that pass our thresholds and enable shortcuts. Our approach (IBVS) is significantly more accurate than Umeyama at similar compute time and slightly less accurate than the dense neural matcher RoMa, but it is our method of choice for low-cost navigation as it is 10$\times$ faster than RoMa on a GPU and runs on a CPU, where RoMa takes minutes per pair.}
\label{tab:edge-level}
\end{table}

RoMa was only run on Umeyama's edges, which only need 9 matching SIFT keypoints for an edge to be valid. This was required due to the intractable time of computing the relative pose of all $n^2$ edges: a pair takes on average $\sim$60 ms with IBVS on one core of an AMD EPYC 7452, while RoMa takes $\sim$600 ms on one NVIDIA RTX 4090 GPU and 4.5GB of VRAM. Running RoMa on a CPU takes up to 3 minutes per frame pair. RoMa is thus more accurate but impractical in real time, while IBVS offers an excellent accuracy/cost trade-off.

\subsection{Trajectory-level results}
\label{subsec:trajectory-level-results}

\begin{figure}[ht!]
    \centering
    \includegraphics[width=1\linewidth]{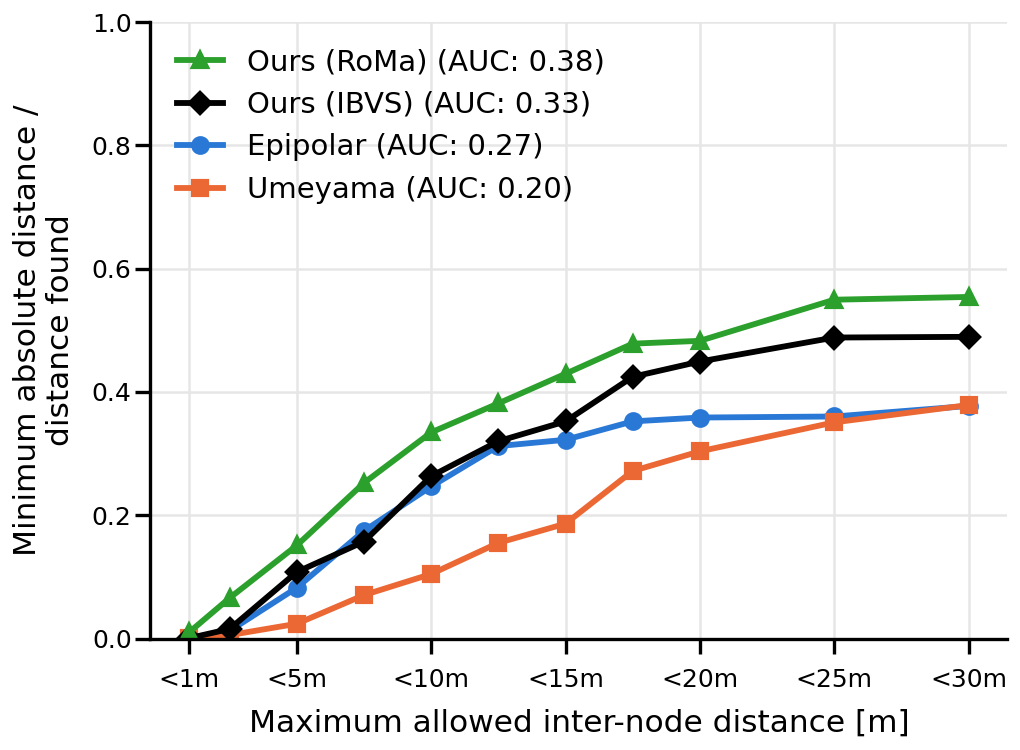}
    \caption{Path length optimality. We compute SPL@M~\cite{anderson2018evaluation} at different error thresholds (in meters). A trajectory scores 0 if any of its edges has an error above M. Scores are normalized by the straight-line GPS path, which is the upper bound, so a score of 1 means GPS-level paths with sub-meter errors. We also report the area under each curve (AUC, higher is better). At strict thresholds (1m, 2.5m), all methods score close to 0. This matches IBVS's cross-path edge error of about 2.6m (Tab.~\ref{tab:edge-level}), and Umeyama's errors are much larger. Looser thresholds accept shorter paths even when some edges are off by 10m or more. IBVS benefits most from this, and depending on the application such errors may be acceptable. All curves plateau after $M \approx 30$m, as the scenes are bounded, distant views share too few keypoints to form edges, and our paths follow graph edges rather than the straight 3D line.}
    \label{fig:trajectory-spl}
\end{figure}

We present the trajectory-level results over multiple methods, each defining its own graph. Table~\ref{tab:trajectory-level} and Figure~\ref{fig:trajectory-spl} compare the Epipolar, Umeyama, IBVS and RoMa graphs.

\begin{table}[ht!]
\centering
\small
\setlength{\tabcolsep}{3pt}
\resizebox{\linewidth}{!}{%
\begin{tabular}{lc|cccc}
\toprule
 & & \multicolumn{4}{c}{Path length [m] $\downarrow$} \\
\cmidrule(lr){3-6}
Method & Time / pair & Campus-1 & Campus-2 & Resort-1 & Resort-2 \\
\midrule
Epipolar    & \textcolor{green!60!black}{70ms} & 53.8  & 135.6 & 93.3 & 244.7 \\
Umeyama     & \textcolor{green!60!black}{60ms} & 52.7  & 95.3  & 60.4 & 224.9 \\
Ours (IBVS) & \textcolor{green!60!black}{60ms} & \underline{47.9} & \underline{88.5} & \underline{58.0} & \underline{207.2} \\
Ours (RoMa) & \begin{tabular}{@{}c@{}}600ms [GPU]\\\textcolor{red!70!black}{3min} [CPU]\end{tabular} & \textbf{39.7} & \textbf{81.2} & \textbf{55.1} & \textbf{202.8} \\
\bottomrule
\end{tabular}
}
\caption{Trajectory-level average distances in meters over 10000 source-target pairs with a 5m maximum error (GPS-based).}
\label{tab:trajectory-level}
\end{table}

\begin{figure}[ht!]
    \centering
    \includegraphics[width=1\linewidth]{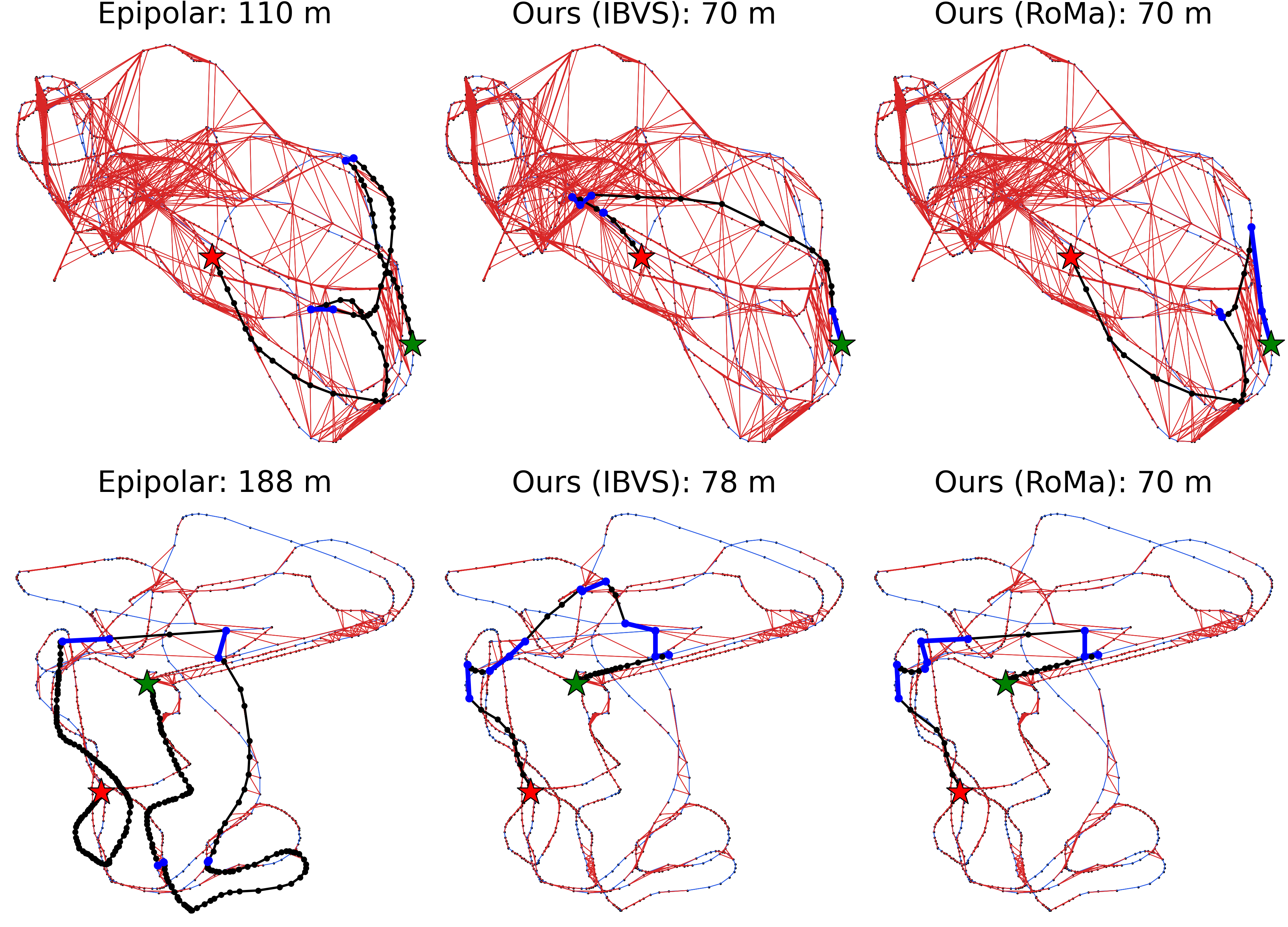}
    \caption{Qualitative results for a single trajectory over the three graphs and two scenes: Epipolar, Ours (IBVS) and Ours (RoMa). Top row: Campus-1, bottom row: Resort-1. All cross-path trajectory edges have errors below 5m. We see that both the IBVS and the RoMa graphs contain many more reliable cross-path edges compared to the Epipolar one, resulting in shorter paths.}
    \label{fig:qualitative-trajectory-level}
\end{figure}

We see that the embeddings-based RoMa graph outperforms all the other ones at 0.38 AUC over the four scenes, while the IBVS-based comes as the second one at 0.33. The other two methods, Epipolar and Umeyama, perform worse. This is aligned with the edge-level trajectory of Table \ref{tab:edge-level}. We note however, that this is far from a perfect score, noting again the practical trade-off of IBVS compared to RoMa. While the embeddings-based matcher yielded better results, this mostly hints the need for more modern image matching techniques beyond SIFT, or better monocular depth estimation models beyond DPT, while maintaining similar speed and memory budgets. All of these could increase the results with just a swap in an underlying module and no algorithmic change.

\paragraphni{Trajectory results on 3D scene reconstructions.} We also compare against the classical alternative where we reconstruct the scene first, then plan in it. From the same keyframes as our graph, the nodes of Table \ref{tab:data}, we run GLOMAP \cite{pan2024glomap} on NetVLAD \cite{arandjelovic2016netvlad} retrieval pairs matched with SuperPoint \cite{detone2018superpoint} and SuperGlue \cite{sarlin2020superglue}. Every node is registered, and a Sim(3) fitted on the GPS brings the model to meters with an RMSE of 0.9--2.5m. We then build a dense mesh with COLMAP multi-view stereo \cite{schonberger2016pixelwise} and screened Poisson reconstruction \cite{kazhdan2013screened}. RRT-Connect \cite{kuffner2000rrt} and PRM \cite{kavraki1996prm} plan in the sparse SfM point cloud. We use a drone modeled as a 0.24m sphere, based on DJI Mini 4 Pro drone, with a 0.1m safety margin. Our paths are the IBVS paths of Table \ref{tab:trajectory-level}, with each node placed at its reconstructed camera center instead of its GPS position. Every path is then judged against the mesh.

\paragraphni{How accurate is the mesh?} We use the GPS of each video image as ground truth. After the Sim(3) fit, a least-squares alignment over the frame-to-frame correspondences \cite{umeyama1991least}, we measure the distance left at every keyframe, the absolute trajectory error (ATE) \cite{sturm2012benchmark}. A trajectory reconstructed with the right shape lands on the GPS everywhere, up to the GPS noise, while a bent or stretched one cannot be corrected by a single similarity. The reconstruction presents an ATE RMSE of 0.93, 2.45, 1.05 and 2.09 on Campus-1, Campus-2, Resort-1 and Resort-2 with a median of 0.7 to 1.7m, almost entirely horizontal, and reconstructed lengths within 3 to 9\% of the GPS between keyframes 50m apart, the vertical having an RMSE of 0.25 to 0.73m. GLOMAP is therefore a fair baseline. Still, an error of about a meter is four times the drone radius, so the GPS cannot tell whether the model is correct at the scale that matters for flying. The recorded flight can, as we show next.



\begin{table}[ht!]
\centering
\small
\setlength{\tabcolsep}{3pt}
\scalebox{0.9}{%
\begin{tabular}{lccccccc}
\toprule
 & Correct & \multicolumn{3}{c}{Success$^\dagger$ [\%] $\uparrow$} & \multicolumn{3}{c}{Distance [m] $\downarrow$} \\
\cmidrule(lr){3-5} \cmidrule(lr){6-8}
Scene & reconstruction? & RRT & PRM & Ours & RRT & PRM & Ours \\
\midrule
Campus-1  & No (14.7\%) & 65 & \textbf{67} & 64 & \textbf{28.7} & 31.4 & 47.9 \\
Campus-2  & No (5.9\%) & 34 & 34 & \textbf{67} & \textbf{56.7} & 61.8 & 88.5 \\
Resort-1  & No (26.3\%) & 52 & 38 & \textbf{82} & 32.6 & \textbf{31.1} & 58.0 \\
Resort-2  & No (14.5\%) & 25 & 25 & \textbf{60} & \textbf{65.8} & 73.5 & 207.2 \\
\bottomrule
\end{tabular}
}
\caption{Planning on a 3D reconstruction vs.\ our graph, over the 10000 (source, target) pairs of Table~\ref{tab:trajectory-level}. Correct reconstruction represents that the virtual drone (0.24m radius) didn't hit the mesh ($<$1m) across all the frames of the video, which are assumed correct. A correct mesh should at least be valid on the known frames. Success$^\dagger$ represents a path that is found and the drone never touches or crosses the MVS mesh, over all pairs, ignoring contacts within the drone radius of the recorded flight, where the drone physically was. Distance is the mean path length over the pairs solved by every method. Every method finds a path for each pair, except PRM on Resort-1 (96\%).}
\label{tab:trajectory-mesh}
\end{table}

\begin{figure}[ht!]
    \centering
    \includegraphics[width=\linewidth]{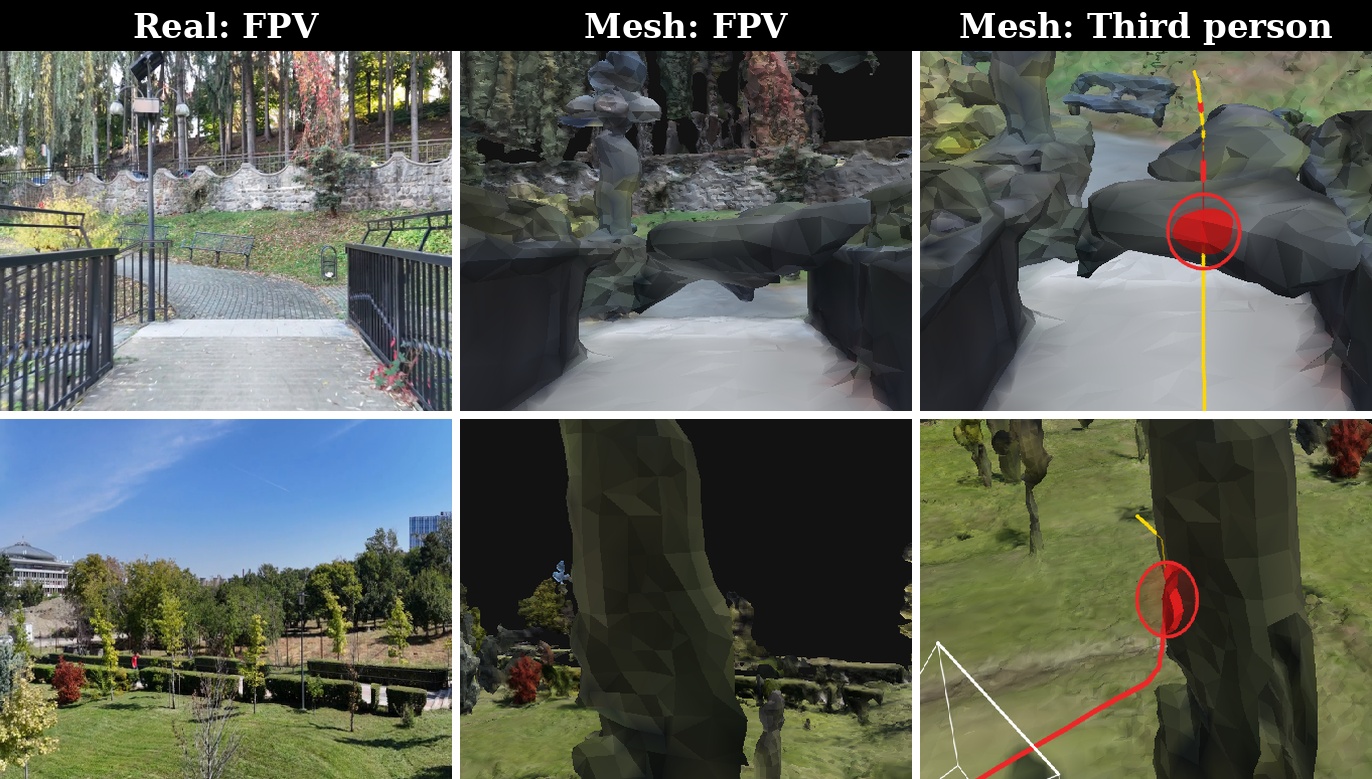}
    \caption{3D reconstruction failures on the flown path. Left: the real image. Middle: the FPV render of the reconstructed 3D model from the same camera pose. Right: a third-person view of the reconstructed model. We expect the video's path to collide with zero objects, however the 3D model adds artifacts, leading to unreliable results. As RRT and PRM build on top of the same point cloud used for meshes, their trajectories are also unreliable.}
    \label{fig:qualitative-mesh-fail}
\end{figure}

Table \ref{tab:trajectory-mesh} shows that our paths are longer than the 3D-based ones. This is expected, as they plan directly over the globally reconstructed point cloud, leading to more straight paths. On the other hand, we follow the nodes, which map to real frame, with cross-path edges being the only source of uncertainty. However, the global planners are limited to the quality of the 3D reconstruction, which, as we've shown, is not accurate (see Figure \ref{fig:qualitative-mesh-fail} for two such cases). Thus, our method, while being more conservative, has a higher degree of success. We have a higher success rate on 3 out of 4 scenes and tie on the fourth.

We observe that the reconstructed mesh has obvious flaws, with added artifacts on the original video's path, which is expected to be valid. While the 3D reconstruction-based (RRT and PRM) algorithms provide a smaller path distance on average, their results are also much less reliable, because they build their solutions on such an erroneous model.

\paragraphni{Online reconstruction with SLAM.} Instead of building the map offline, a drone could build it while flying. We run MASt3R-SLAM \cite{murai2025mast3rslam}, a dense monocular SLAM, on each video at 10\,Hz with its default, calibration-free settings, only raising its keyframe capacity to what each flight needs, on one RTX 4090 (24\,GB) per scene. None of the four flights yields a usable map. Its global optimization keeps dense per-pixel matches for every pair of connected keyframes on the GPU, and runs out of memory after 14 to 51\% of the frames on every flight. The rest of the video is only tracked, without loop closure, and on Resort-1 only half of the graph's nodes are covered. After a Sim(3) alignment, its camera positions are 16 to 39\,m off the GPS (0.9 to 2.5\,m for GLOMAP), and only 31 to 82\% of the positions the drone flew through are free in its own map (73.7 to 94.1\% for GLOMAP, Table \ref{tab:trajectory-mesh}). On these flights and this hardware, the online alternative thus fails before any planning starts.

\subsection{Online Inference}

For online inference, we use two flights from a different day in the same scene: Campus-3 overlapping with Campus-1 and Resort-3 with Resort-1. We uniformly sample 100 frames from the two videos and run the image registration method on top of our best graphs from Table \ref{tab:trajectory-level}. In Table \ref{tab:online-inference} we present our results.

\begin{table}[ht!]
\centering
\small
\setlength{\tabcolsep}{4pt}
\resizebox{\linewidth}{!}{%
\begin{tabular}{llcccc}
\toprule
 & & \multicolumn{2}{c}{Campus-3} & \multicolumn{2}{c}{Resort-3} \\
\cmidrule(lr){3-4} \cmidrule(lr){5-6}
Method & Threshold & FMR [\%] & Error [m] & FMR [\%] & Error [m] \\
\midrule
SIFT & (100, 0.75) & 11 & 1.8 & 20 & 3.1 \\
$[\mathcal{O}(n \odot kp^2)]$ & (200, 0.85) & 68 & 7.5 & 28 & 3.8 \\
\midrule
DINOv2 & 0.95 & 11 & 1.7 & 10 & 3.4 \\
$[\mathcal{O}(n \odot d)]$ & 0.9 & 73 & 5.9 & 24 & 5.3 \\
 & 0.75 & 100 & 6.6 & 95 & 43.7 \\
\bottomrule
\end{tabular}
}
\caption{Online inference. We register 100 frames from two new flights against Campus-1 and Resort-1, respectively. SIFT threshold: (max distance, ratio); DINOv2 threshold: cosine similarity. FMR (found match rate): the percentage of frames registered to at least one graph node. Error: the mean horizontal distance from a registered frame's GPS position to its most similar graph node.}
\label{tab:online-inference}
\end{table}

\begin{figure}[ht!]
    \centering
    \includegraphics[width=1\linewidth]{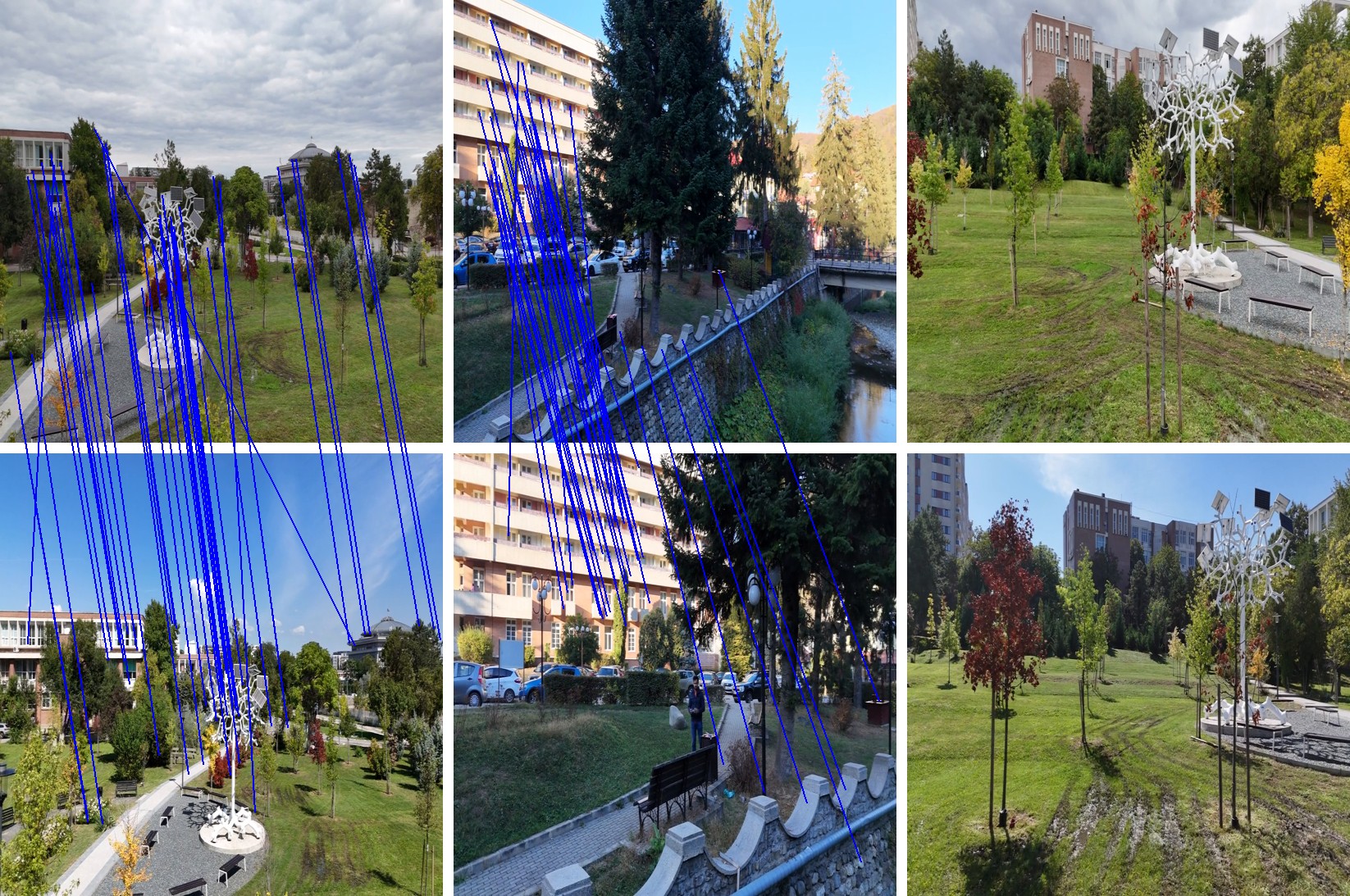}
    \caption{Online inference qualitative examples. Top: the query frame. Bottom: its top-1 matched node. We present 3 cases. Left: The default SIFT parameters fail to register the image, only the loosened ones work. Middle: The SIFT (loose) registers the image, but its top-1 is $>$5 meters away, while DINOv2 (0.9)'s top-1 is closer. Right: Only DINOv2 (0.9) manages to register the image.}
    \label{fig:online-inference-examples}
\end{figure}

We run five image registration configurations over frames of the two new flights. The SIFT baseline is using the same thresholds as offline graph computation. This is expected to misbehave, as the SIFT keypoints are not as robust to real-world changes as more modern neural-based embeddings. To fix this, we run a loosened SIFT configuration (Lowe ratio: 0.75 $\rightarrow$ 0.85 and max\_distance: 100 $\rightarrow$ 200), which permits more similar images, while increasing the risk of false positives. Additionally, we run an embeddings-based image matcher using DINOv2 \cite{oquab2024dinov2} with three cosine similarities: 0.75, 0.9 and 0.95. Unlike graph construction, where the cosine similarity only pre-filters pairs before SIFT matching (Figure \ref{fig:embeddings-vs-full-connect}), this alone decides the registration, so we report a loose (0.75), a middle (0.9) and a strict (0.95) threshold. Per query, SIFT matches the keypoints of all $n$ graph nodes, $\mathcal{O}(n \odot kp^2)$ for $kp$ keypoints per image, while DINOv2 compares one $d$-dimensional embedding per node, $\mathcal{O}(n \odot d)$. On Resort-3, DINOv2 (0.75) registers 95\% of the frames at a mean error of 43.7m because most of the second flight is outside the area covered by Resort-1's graph: the nearest graph node to a query is a median of 33m away (0.8m on Campus-3). The strict matchers (SIFT, DINOv2 (0.95)) mostly abstain there and keep the error near 3m, at the cost of registering few frames, while looser thresholds register false positives instead of rejecting them. We present three qualitative examples in Figure \ref{fig:online-inference-examples}.

\subsection{Ablation studies}
\label{subsec:ablation-studies}

\paragraphni{Image-level embeddings speed-up vs. performance.} In Figure \ref{fig:embeddings-vs-full-connect} we present our results:

\begin{figure}[ht!]
    \centering
    \includegraphics[width=1\linewidth]{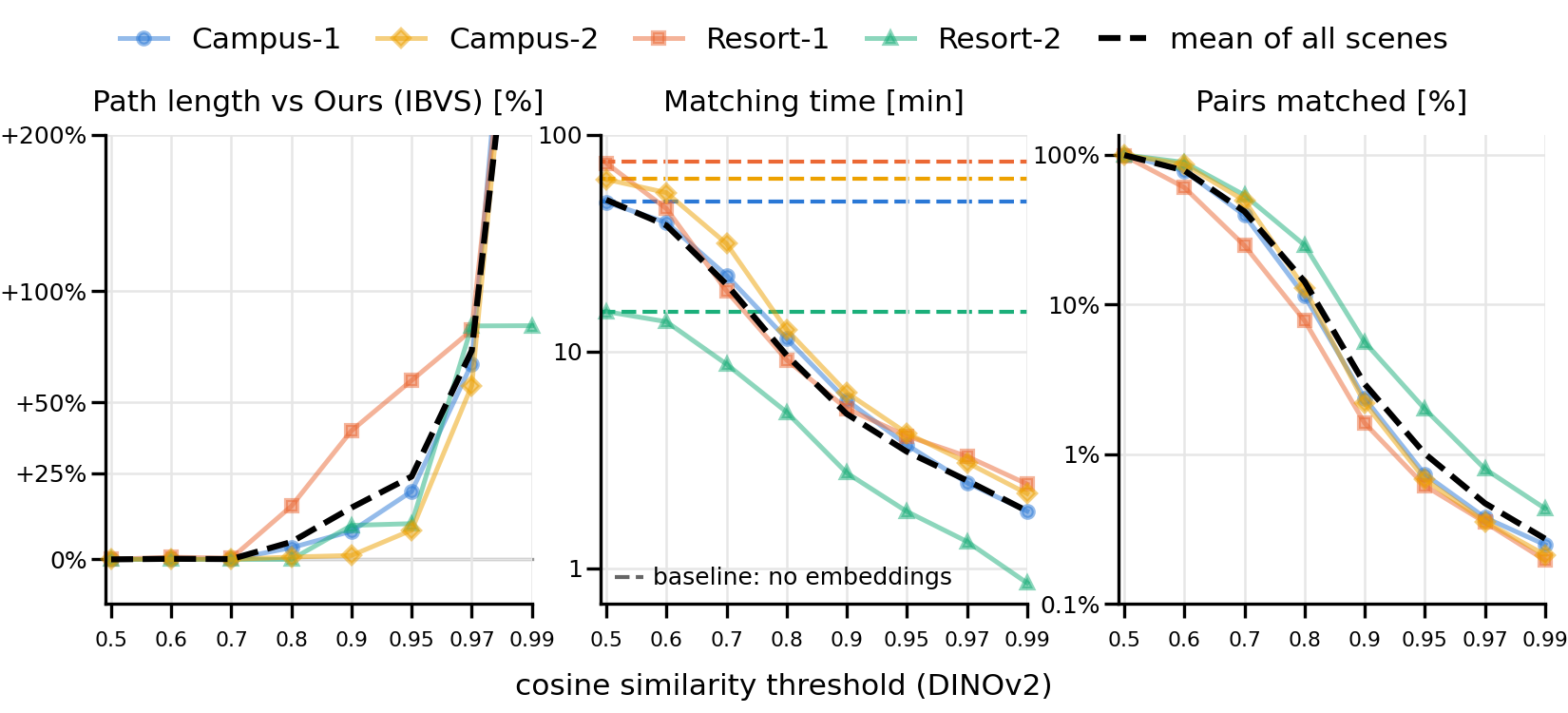}
    \caption{Image-level embeddings ablation. We use DINOv2 to run a fast pre-filter step before the full $O(kp^2)$ matching step when creating new edges. Left: relative path length increase compared to the full quadratic baseline. Paths can become worse because some edges on the shortest paths are pre-filtered before the matcher. Middle: total graph construction duration per image embedding threshold. Right: percentage of the edge candidate pairs still running the full image matching computation.}
    \label{fig:embeddings-vs-full-connect}
\end{figure}

The plot above shows us that using a global image matching pre-filter can greatly help with performance. At a DINOv2 cosine similarity threshold of 0.8, we get an average of $\sim$80\% time decrease for just a 5\% performance hit (50.4 min $\rightarrow$ 9.6 min).

\begin{figure}[ht!]
    \includegraphics[width=1\linewidth]{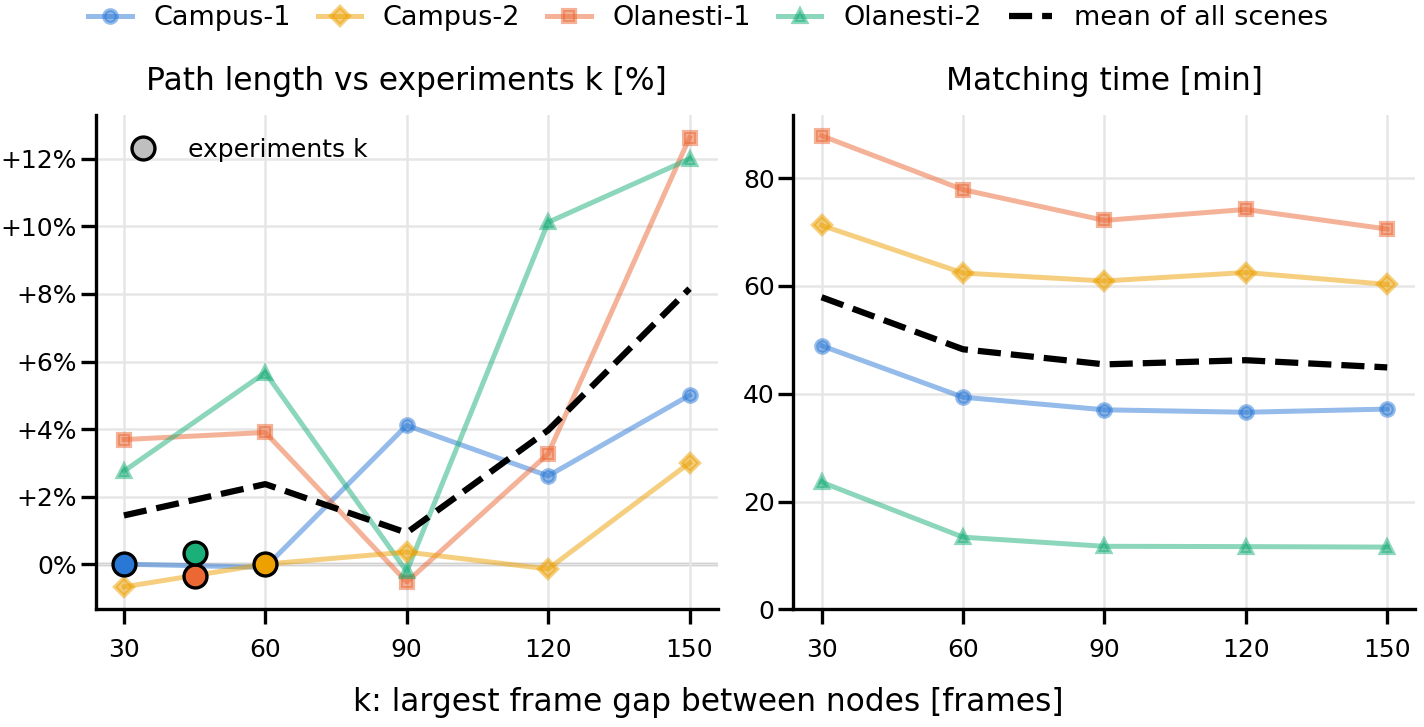}
    \caption{Frame sparsity level experiment. We ablate the choice of k, which represents the maximum number of frames we skip from the original video when constructing the graph. The dots represent the actual choices we made, before any evaluation, namely $k=(30, 60, 45, 45)$ for Campus-1, Campus-2, Resort-1 and Resort-2. We compare the performance against the trajectory results of Table \ref{tab:trajectory-level} for the IBVS graph only. We observe a decrease in performance, as less data is used.}
    \label{fig:k-vs-performance}
\end{figure}

\paragraphni{Sparse-level (k) vs. performance.} In Figure \ref{fig:k-vs-performance} we present the results of ablating the sparsity level (k) given a raw video when constructing the graph.

As expected, the graphs get worse performance as we skip more frames, while the graph construction duration lowers. Notably, this value is not the fixed number of frames that we skip, but rather the maximum allowed value. We rely on these initial edges to be valid in case the cross-path edges fail, so the graph remains connected. Thus, our method starts from this $k$ value and halves it $k \rightarrow k/2, \dots, k/k$ until an edge can be formed using the SIFT matching default parameters that we choose. As the videos we use are shot at 29.97\,FPS and fly at an average speed of 2.2m/s (Table \ref{tab:data}), we observe that any starting value between 30 (1 second) and 60 (2 seconds) is acceptable on average.

\begin{figure}[ht!]
    \includegraphics[width=1\linewidth]{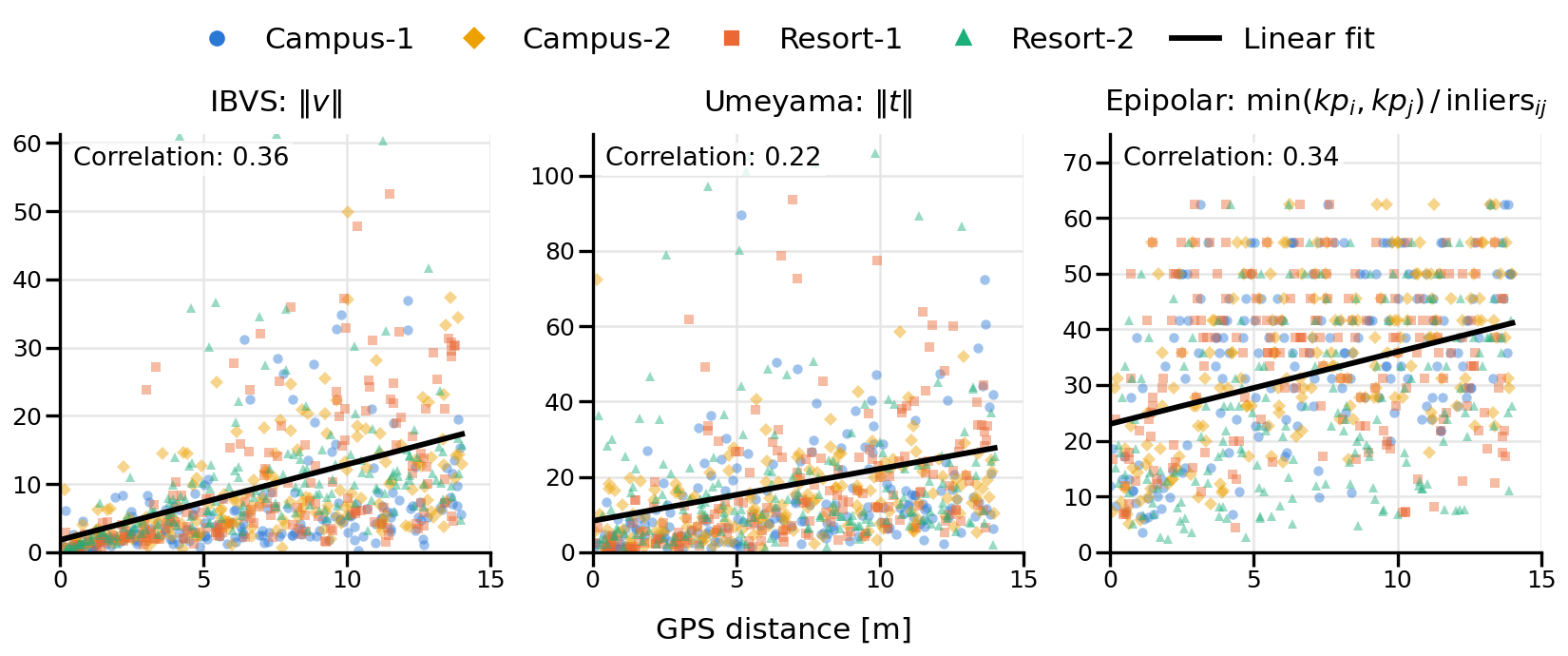}
    \caption{Image-based edge weights vs. GPS distance. We sample multiple edges between $\sim$ 0 and 15 meters across all scenes and across all graphs from Table \ref{tab:trajectory-level}. We create a scatter plot of each edge-level weight ($|v|$ for IBVS, $|t|$ Umeyama and $S_{ij}$ for Epipolar) against the ground truth GPS distance of each edge. We observe on average a stronger correlation between the IBVS weight and the real distance.}
    \label{fig:edge-weights-vs-gps}
\end{figure}

\paragraphni{Image-based edge weights vs. GPS distance.} We present the results of this ablation in Figure \ref{fig:edge-weights-vs-gps}.

We observe that the IBVS-based $||v||$ (norm of linear velocity) correlates best with the GPS distance. This further validates the fact that it is a good proxy for the actual distance and can be used for trajectory computation. The Epipolar weight is computed as the ratio between the number of keypoints of the two images over the number of inliers. As we only store up to 500 keypoints per image, the data turns out to be a divisor of 500. This explains why the data has horizontal lines at various locations.

\begin{figure}[ht!]
    \centering
    \includegraphics[width=1\linewidth]{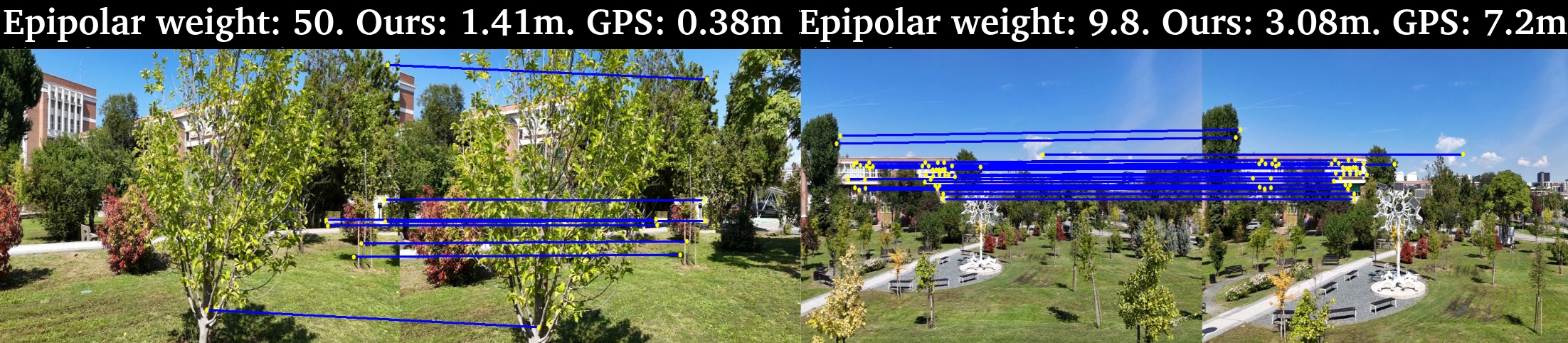}
    \caption{Epipolar geometry ambiguity failing to account for the real distance between two views. Left: Two very close images (38cm apart) with an epipolar weight of 50 due to few matches. Right: Farther away images (7.2m apart) with a weight of 9.8. In both cases, our monocular depth based estimations of 1.4m and 3.08m are closer to the ground truth. It further validates that using a depth-based geometrical cue is more sound, as opposed to a pure appearance one through just the number of matches.}
    \label{fig:epipolar-fail-case}
\end{figure}

In Figure \ref{fig:epipolar-fail-case} we present a failure case of the epipolar-based weight compared to the IBVS-based one, showcasing one more time the importance of the underlying unsupervised depth to the process of monocular trajectory computation.

\begin{figure}[ht!]
    \centering
    \includegraphics[width=1\linewidth]{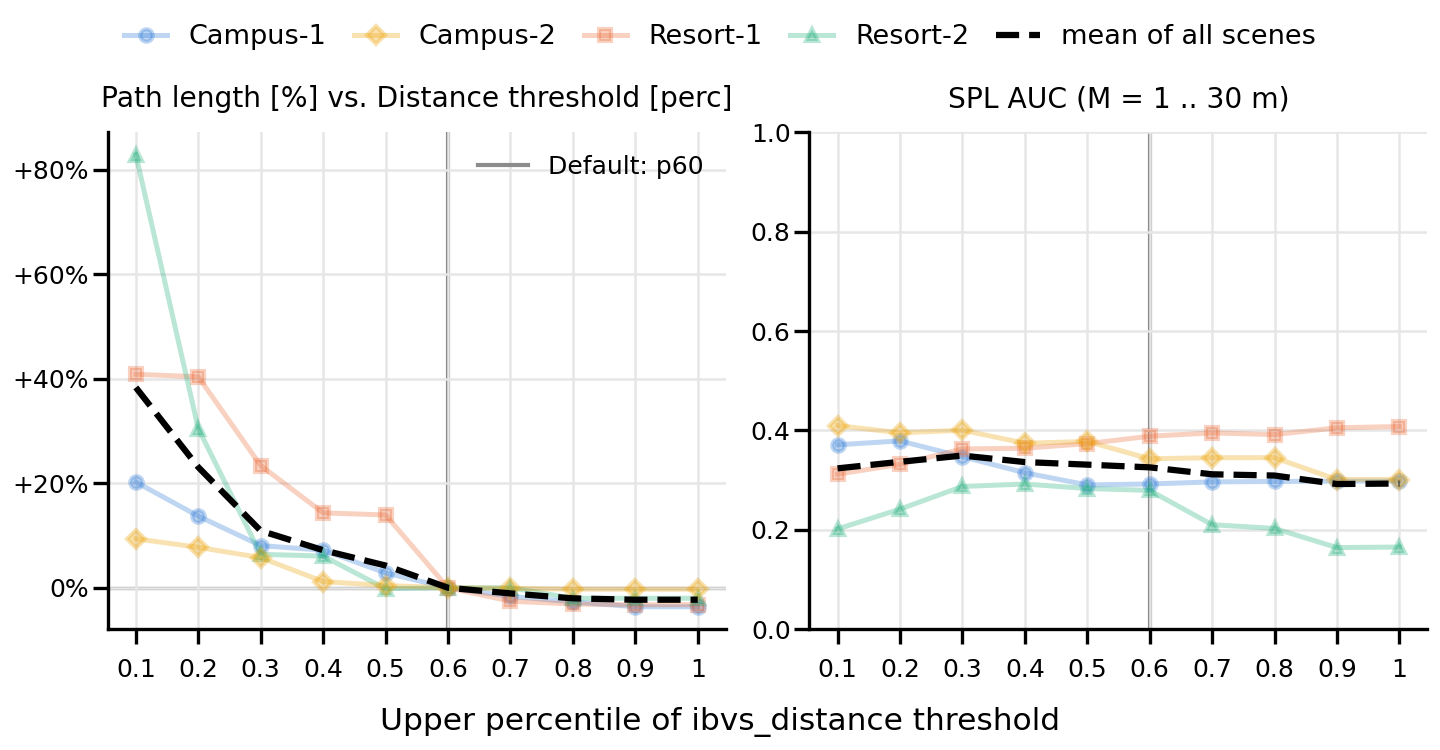}
    \caption{Depth thresholding: performance vs.\ the percentile of the depth-based edge distance above which an edge is dropped (grey bar: our default, p60). Left: average path length relative to p60, with the 5m error limit of Table \ref{tab:trajectory-level}. Lower is better. Right: area under the SPL@M curve of Figure \ref{fig:trajectory-spl} ($M$ from 1 to 30m). Higher is better. Low thresholds drop the long cross-path edges, so paths get longer (+38\% at p10). High thresholds barely shorten them (-2\% at p100), but add long edges with large errors, so the AUC drops from 0.33 at p60 to 0.29. Our p60 is not the best AUC (0.35 at p30, for 11\% longer paths), however it is in the acceptable bounds as we did not optimize for this hyper-parameter and finding it requires a train set where GPS is allowed, which is not our setup.}
    \label{fig:depth-thresholding-vs-performance}
    \vspace{-1.0em}
\end{figure}

\paragraphni{Distance thresholding vs. performance.} We ablate the distance threshold over multiple percentiles against the GPS ground truth. In Table \ref{tab:trajectory-level}, we have used a fixed value of p60, representing the upper bound of (unscaled) depth-based distance values as extracted by DPT over each scene. Any edge with an estimated distance above this threshold, is not added to the graph, even if it has enough matches. We do this to avoid too long edges, as we know that the projection error increases with the edge length, as per Table \ref{tab:edge-level}. In Figure \ref{fig:depth-thresholding-vs-performance} we present our results.

\section{Conclusion}

We showed that a graph of views, built only from the frames of a monocular video, is enough to compute trajectories between any two of its views, without a global 3D model and without pose data. Each edge is a single IBVS step computed from sparse keypoint matches and zero-shot monocular depth, and each trajectory is a shortest path over hops that were either flown or verified by image matching. On four real UAV flights, monocular depth makes the difference. IBVS edges yield paths 4 to 9\% shorter than the Umeyama graph and 11 to 38\% shorter than the appearance-only epipolar graph. Moreover, the embedding-based RoMa improves over the IBVS edges, however the cost of computing is much greater, making the solution impractical. A real-time embedding-based solution would be the best of the two worlds.

Compared with planning on a GLOMAP reconstruction, our paths are longer, as they follow the flown route, but on three of the four scenes they collide with the dense mesh less often, and succeed 1.6 to 2.4 times as often as the best planner once the space the drone flew through is trusted.

A limitation is given by the fact that cross-path edges are checked for visual overlap but not for free-space, and they cause all of our crashes away from the flown route. Connecting the graph has a quadratic cost, which a global-descriptor pre-filter cuts by 80\% for 5\% longer paths. Registering frames from a new flight needs a matcher and a threshold chosen per scene. The learned matches \cite{sarlin2020superglue} and video consistent depth \cite{chou2025flashdepth} can be swapped in without changing the method.

\section*{Acknowledgements}

This work is supported in part by projects ``Romanian Hub for Artificial Intelligence - HRIA'', Smart Growth, Digitization and Financial Instruments Program, 2021-2027 (MySMIS No. 334906) and ``European Lighthouse of AI for Sustainability - ELIAS'', Horizon Europe program (Grant No. 101120237).

\section*{LLM Usage Statement}

We used Anthropic's and OpenAI's LLMs (e.g., GPT-6 Luna and Claude Opus 5.5) to improve the grammar, coherence and reduce the typos while writing. We also used them to debug and validate the reproducibility of the code for the experiments. All core ideas, experimental designs, analyses, and scientific claims were conceived and verified entirely by the authors.



{
    \small
\begin{thebibliography}{42}
\providecommand{\natexlab}[1]{#1}
\providecommand{\url}[1]{\texttt{#1}}
\expandafter\ifx\csname urlstyle\endcsname\relax
  \providecommand{\doi}[1]{doi: #1}\else
  \providecommand{\doi}{doi: \begingroup \urlstyle{rm}\Url}\fi

\bibitem[Adamkiewicz et~al.(2022)Adamkiewicz, Chen, Caccavale, Gardner,
  Culbertson, Bohg, and Schwager]{adamkiewicz2022ral}
Michal Adamkiewicz, Timothy Chen, Adam Caccavale, Rachel Gardner, Preston
  Culbertson, Jeannette Bohg, and Mac Schwager.
\newblock Vision-only robot navigation in a neural radiance world.
\newblock \emph{IEEE Robotics and Automation Letters}, 7\penalty0 (2):\penalty0
  4606--4613, 2022.

\bibitem[Airinei et~al.(2025)Airinei, Burceanu, and
  Leordeanu]{airinei2025inside}
Daniel Airinei, Elena Burceanu, and Marius Leordeanu.
\newblock Inside knowledge: Graph-based path generation with explainable data
  augmentation and curriculum learning for visual indoor navigation.
\newblock In \emph{IEEE/CVF International Conference on Computer Vision
  Workshops (ICCVW)}, pages 1745--1754, 2025.

\bibitem[Anderson et~al.(2018)Anderson, Chang, Chaplot, Dosovitskiy, Gupta,
  Koltun, Kosecka, Malik, Mottaghi, Savva, and Zamir]{anderson2018evaluation}
Peter Anderson, Angel Chang, Devendra~Singh Chaplot, Alexey Dosovitskiy,
  Saurabh Gupta, Vladlen Koltun, Jana Kosecka, Jitendra Malik, Roozbeh
  Mottaghi, Manolis Savva, and Amir~R. Zamir.
\newblock On evaluation of embodied navigation agents.
\newblock \emph{arXiv preprint arXiv:1807.06757}, 2018.

\bibitem[Arandjelovi{\'c} et~al.(2016)Arandjelovi{\'c}, Gronat, Torii, Pajdla,
  and Sivic]{arandjelovic2016netvlad}
Relja Arandjelovi{\'c}, Petr Gronat, Akihiko Torii, Tomas Pajdla, and Josef
  Sivic.
\newblock {NetVLAD}: {CNN} architecture for weakly supervised place
  recognition.
\newblock In \emph{IEEE Conference on Computer Vision and Pattern Recognition
  (CVPR)}, pages 5297--5307, 2016.

\bibitem[Besl and McKay(1992)]{besl1992icp}
Paul~J. Besl and Neil~D. McKay.
\newblock A method for registration of 3-{D} shapes.
\newblock \emph{IEEE Transactions on Pattern Analysis and Machine
  Intelligence}, 14\penalty0 (2):\penalty0 239--256, 1992.

\bibitem[Booij et~al.(2007)Booij, Terwijn, Zivkovic, and
  Kr\"{o}se]{booij2007icra}
Olaf Booij, Bas Terwijn, Zoran Zivkovic, and Ben Kr\"{o}se.
\newblock Navigation using an appearance based topological map.
\newblock In \emph{IEEE International Conference on Robotics and Automation
  (ICRA)}, pages 3927--3932, 2007.

\bibitem[Campos et~al.(2021)Campos, Elvira, G{\'o}mez~Rodr{\'i}guez, Montiel,
  and Tard{\'o}s]{campos2021orb}
Carlos Campos, Richard Elvira, Juan~J. G{\'o}mez~Rodr{\'i}guez, Jos{\'e} M.~M.
  Montiel, and Juan~D. Tard{\'o}s.
\newblock {ORB-SLAM3}: An accurate open-source library for visual,
  visual--inertial, and multimap {SLAM}.
\newblock \emph{IEEE Transactions on Robotics}, 37\penalty0 (6):\penalty0
  1874--1890, 2021.

\bibitem[Chaumette and Hutchinson(2006)]{chaumette2006visual}
Fran\c{c}ois Chaumette and Seth Hutchinson.
\newblock Visual servo control, part {I}: Basic approaches.
\newblock \emph{IEEE Robotics \& Automation Magazine}, 13\penalty0
  (4):\penalty0 82--90, 2006.

\bibitem[Chen et~al.(2025)Chen, Shorinwa, Bruno, Swann, Yu, Zeng, Nagami,
  Dames, and Schwager]{chen2025tro}
Timothy Chen, Ola Shorinwa, Joseph Bruno, Aiden Swann, Javier Yu, Weijia Zeng,
  Keiko Nagami, Philip Dames, and Mac Schwager.
\newblock {Splat-Nav}: Safe real-time robot navigation in {G}aussian splatting
  maps.
\newblock \emph{IEEE Transactions on Robotics}, 41:\penalty0 2765--2784, 2025.

\bibitem[Chen and Birchfield(2009)]{chen2009tro}
Zhichao Chen and Stanley~T. Birchfield.
\newblock Qualitative vision-based path following.
\newblock \emph{IEEE Transactions on Robotics}, 25\penalty0 (3):\penalty0
  749--754, 2009.

\bibitem[Chou et~al.(2025)Chou, Xian, Yang, Abdelfattah, Hariharan, Snavely,
  Yu, and Debevec]{chou2025flashdepth}
Gene Chou, Wenqi Xian, Guandao Yang, Mohamed Abdelfattah, Bharath Hariharan,
  Noah Snavely, Ning Yu, and Paul Debevec.
\newblock {FlashDepth}: Real-time streaming video depth estimation at {2K}
  resolution.
\newblock In \emph{IEEE/CVF International Conference on Computer Vision
  (ICCV)}, pages 9638--9648, 2025.

\bibitem[Corke(2023)]{corke2023robotics}
Peter Corke.
\newblock \emph{Robotics, Vision and Control: Fundamental Algorithms in
  {Python}}.
\newblock Springer, 3rd edition, 2023.

\bibitem[DeTone et~al.(2018)DeTone, Malisiewicz, and
  Rabinovich]{detone2018superpoint}
Daniel DeTone, Tomasz Malisiewicz, and Andrew Rabinovich.
\newblock {SuperPoint}: Self-supervised interest point detection and
  description.
\newblock In \emph{IEEE Conference on Computer Vision and Pattern Recognition
  Workshops (CVPRW)}, pages 224--236, 2018.

\bibitem[Dijkstra(1959)]{dijkstra1959note}
Edsger~W. Dijkstra.
\newblock A note on two problems in connexion with graphs.
\newblock \emph{Numerische Mathematik}, 1\penalty0 (1):\penalty0 269--271,
  1959.

\bibitem[Diosi et~al.(2011)Diosi, {\v{S}}egvi{\'c}, Remazeilles, and
  Chaumette]{diosi2011tits}
Albert Diosi, Sini{\v{s}}a {\v{S}}egvi{\'c}, Anthony Remazeilles, and
  Fran\c{c}ois Chaumette.
\newblock Experimental evaluation of autonomous driving based on visual memory
  and image-based visual servoing.
\newblock \emph{IEEE Transactions on Intelligent Transportation Systems},
  12\penalty0 (3):\penalty0 870--883, 2011.

\bibitem[Edstedt et~al.(2024)Edstedt, Sun, B{\"o}kman, Wadenb{\"a}ck, and
  Felsberg]{edstedt2024roma}
Johan Edstedt, Qiyu Sun, Georg B{\"o}kman, M{\aa}rten Wadenb{\"a}ck, and
  Michael Felsberg.
\newblock {RoMa}: Robust dense feature matching.
\newblock In \emph{Proceedings of the IEEE/CVF Conference on Computer Vision
  and Pattern Recognition (CVPR)}, pages 19790--19800, 2024.

\bibitem[Espiau et~al.(1992)Espiau, Chaumette, and Rives]{espiau1992tra}
Bernard Espiau, Fran\c{c}ois Chaumette, and Patrick Rives.
\newblock A new approach to visual servoing in robotics.
\newblock \emph{IEEE Transactions on Robotics and Automation}, 8\penalty0
  (3):\penalty0 313--326, 1992.

\bibitem[Fraundorfer et~al.(2007)Fraundorfer, Engels, and
  Nist{\'e}r]{fraundorfer2007iros}
Friedrich Fraundorfer, Christopher Engels, and David Nist{\'e}r.
\newblock Topological mapping, localization and navigation using image
  collections.
\newblock In \emph{IEEE/RSJ International Conference on Intelligent Robots and
  Systems (IROS)}, pages 3872--3877, 2007.

\bibitem[Gyagenda et~al.(2022)Gyagenda, Hatilima, Roth, and
  Zhmud]{gyagenda2022review}
Nasser Gyagenda, Jasper~V Hatilima, Hubert Roth, and Vadim Zhmud.
\newblock A review of gnss-independent uav navigation techniques.
\newblock \emph{Robotics and Autonomous Systems}, 152:\penalty0 104069, 2022.

\bibitem[Hartley and Zisserman(2004)]{hartley2004multiple}
Richard Hartley and Andrew Zisserman.
\newblock \emph{Multiple View Geometry in Computer Vision}.
\newblock Cambridge University Press, 2nd edition, 2004.

\bibitem[Kabsch(1976)]{kabsch1976}
Wolfgang Kabsch.
\newblock A solution for the best rotation to relate two sets of vectors.
\newblock \emph{Acta Crystallographica Section A}, 32\penalty0 (5):\penalty0
  922--923, 1976.

\bibitem[Kavraki et~al.(1996)Kavraki, \v{S}vestka, Latombe, and
  Overmars]{kavraki1996prm}
Lydia~E. Kavraki, Petr \v{S}vestka, Jean-Claude Latombe, and Mark~H. Overmars.
\newblock Probabilistic roadmaps for path planning in high-dimensional
  configuration spaces.
\newblock \emph{IEEE Transactions on Robotics and Automation}, 12\penalty0
  (4):\penalty0 566--580, 1996.

\bibitem[Kazhdan and Hoppe(2013)]{kazhdan2013screened}
Michael Kazhdan and Hugues Hoppe.
\newblock Screened poisson surface reconstruction.
\newblock \emph{ACM Transactions on Graphics}, 32\penalty0 (3):\penalty0
  29:1--29:13, 2013.

\bibitem[Krajn{\'i}k et~al.(2010)Krajn{\'i}k, Faigl, Von{\'a}sek, Ko{\v{s}}nar,
  Kulich, and P{\v{r}}eu{\v{c}}il]{krajnik2010jfr}
Tom{\'a}{\v{s}} Krajn{\'i}k, Jan Faigl, Vojt{\v{e}}ch Von{\'a}sek, Karel
  Ko{\v{s}}nar, Miroslav Kulich, and Libor P{\v{r}}eu{\v{c}}il.
\newblock Simple yet stable bearing-only navigation.
\newblock \emph{Journal of Field Robotics}, 27\penalty0 (5):\penalty0 511--533,
  2010.

\bibitem[Krajn{\'i}k et~al.(2018)Krajn{\'i}k, Majer, Halodov{\'a}, and
  Vintr]{krajnik2018iros}
Tom{\'a}{\v{s}} Krajn{\'i}k, Filip Majer, Lucie Halodov{\'a}, and
  Tom{\'a}{\v{s}} Vintr.
\newblock Navigation without localisation: reliable teach and repeat based on
  the convergence theorem.
\newblock In \emph{IEEE/RSJ International Conference on Intelligent Robots and
  Systems (IROS)}, pages 1657--1664, 2018.

\bibitem[Kuffner and LaValle(2000)]{kuffner2000rrt}
James~J. Kuffner and Steven~M. LaValle.
\newblock {RRT}-connect: An efficient approach to single-query path planning.
\newblock In \emph{IEEE International Conference on Robotics and Automation
  (ICRA)}, pages 995--1001, 2000.

\bibitem[LaValle(1998)]{lavalle1998rapidly}
Steven~M. LaValle.
\newblock Rapidly-exploring random trees: A new tool for path planning.
\newblock Technical Report TR 98-11, Computer Science Department, Iowa State
  University, 1998.

\bibitem[Lowe(2004)]{lowe2004distinctive}
David~G. Lowe.
\newblock Distinctive image features from scale-invariant keypoints.
\newblock \emph{International Journal of Computer Vision}, 60\penalty0
  (2):\penalty0 91--110, 2004.

\bibitem[Murai et~al.(2025)Murai, Dexheimer, and Davison]{murai2025mast3rslam}
Riku Murai, Eric Dexheimer, and Andrew~J. Davison.
\newblock {MASt3R-SLAM}: Real-time dense {SLAM} with {3D} reconstruction
  priors.
\newblock In \emph{Proceedings of the IEEE/CVF Conference on Computer Vision
  and Pattern Recognition (CVPR)}, 2025.

\bibitem[Nist{\'e}r(2004)]{nister2004tpami}
David Nist{\'e}r.
\newblock An efficient solution to the five-point relative pose problem.
\newblock \emph{IEEE Transactions on Pattern Analysis and Machine
  Intelligence}, 26\penalty0 (6):\penalty0 756--770, 2004.

\bibitem[Oquab et~al.(2024)Oquab, Darcet, Moutakanni, Vo, Szafraniec, Khalidov,
  Fernandez, Haziza, Massa, El-Nouby, Assran, Ballas, Galuba, Howes, Huang, Li,
  Misra, Rabbat, Sharma, Synnaeve, Xu, J\'{e}gou, Mairal, Labatut, Joulin, and
  Bojanowski]{oquab2024dinov2}
Maxime Oquab, Timoth\'{e}e Darcet, Th\'{e}o Moutakanni, Huy~V. Vo, Marc
  Szafraniec, Vasil Khalidov, Pierre Fernandez, Daniel Haziza, Francisco Massa,
  Alaaeldin El-Nouby, Mahmoud Assran, Nicolas Ballas, Wojciech Galuba, Russell
  Howes, Po-Yao Huang, Shang-Wen Li, Ishan Misra, Michael Rabbat, Vasu Sharma,
  Gabriel Synnaeve, Hu Xu, Herv\'{e} J\'{e}gou, Julien Mairal, Patrick Labatut,
  Armand Joulin, and Piotr Bojanowski.
\newblock {DINOv2}: Learning robust visual features without supervision.
\newblock \emph{Transactions on Machine Learning Research}, 2024.

\bibitem[Pan et~al.(2024)Pan, Bar{\'a}th, Pollefeys, and
  Sch{\"o}nberger]{pan2024glomap}
Linfei Pan, D{\'a}niel Bar{\'a}th, Marc Pollefeys, and Johannes~L.
  Sch{\"o}nberger.
\newblock Global structure-from-motion revisited.
\newblock In \emph{European Conference on Computer Vision (ECCV)}, 2024.

\bibitem[Ranftl et~al.(2021)Ranftl, Bochkovskiy, and Koltun]{ranftl2021vision}
Ren{\'e} Ranftl, Alexey Bochkovskiy, and Vladlen Koltun.
\newblock Vision transformers for dense prediction.
\newblock In \emph{IEEE/CVF International Conference on Computer Vision
  (ICCV)}, pages 12179--12188, 2021.

\bibitem[Sarlin et~al.(2019)Sarlin, Cadena, Siegwart, and
  Dymczyk]{sarlin2019coarse}
Paul-Edouard Sarlin, Cesar Cadena, Roland Siegwart, and Marcin Dymczyk.
\newblock From coarse to fine: Robust hierarchical localization at large scale.
\newblock In \emph{IEEE/CVF Conference on Computer Vision and Pattern
  Recognition (CVPR)}, pages 12716--12725, 2019.

\bibitem[Sarlin et~al.(2020)Sarlin, DeTone, Malisiewicz, and
  Rabinovich]{sarlin2020superglue}
Paul-Edouard Sarlin, Daniel DeTone, Tomasz Malisiewicz, and Andrew Rabinovich.
\newblock {SuperGlue}: Learning feature matching with graph neural networks.
\newblock In \emph{IEEE/CVF Conference on Computer Vision and Pattern
  Recognition (CVPR)}, pages 4938--4947, 2020.

\bibitem[Sch{\"o}nberger and Frahm(2016)]{schonberger2016structure}
Johannes~L. Sch{\"o}nberger and Jan-Michael Frahm.
\newblock Structure-from-motion revisited.
\newblock In \emph{IEEE Conference on Computer Vision and Pattern Recognition
  (CVPR)}, pages 4104--4113, 2016.

\bibitem[Sch{\"o}nberger et~al.(2016)Sch{\"o}nberger, Zheng, Frahm, and
  Pollefeys]{schonberger2016pixelwise}
Johannes~L. Sch{\"o}nberger, Enliang Zheng, Jan-Michael Frahm, and Marc
  Pollefeys.
\newblock Pixelwise view selection for unstructured multi-view stereo.
\newblock In \emph{European Conference on Computer Vision (ECCV)}, 2016.

\bibitem[{\v{S}}egvi{\'c} et~al.(2009){\v{S}}egvi{\'c}, Remazeilles, Diosi, and
  Chaumette]{segvic2009cviu}
Sini{\v{s}}a {\v{S}}egvi{\'c}, Anthony Remazeilles, Albert Diosi, and
  Fran\c{c}ois Chaumette.
\newblock A mapping and localization framework for scalable appearance-based
  navigation.
\newblock \emph{Computer Vision and Image Understanding}, 113\penalty0
  (2):\penalty0 172--187, 2009.

\bibitem[Sturm et~al.(2012)Sturm, Engelhard, Endres, Burgard, and
  Cremers]{sturm2012benchmark}
J{\"u}rgen Sturm, Nikolas Engelhard, Felix Endres, Wolfram Burgard, and Daniel
  Cremers.
\newblock A benchmark for the evaluation of {RGB-D} {SLAM} systems.
\newblock In \emph{IEEE/RSJ International Conference on Intelligent Robots and
  Systems (IROS)}, pages 573--580, 2012.

\bibitem[Sun et~al.(2021)Sun, Shen, Wang, Bao, and Zhou]{sun2021loftr}
Jiaming Sun, Zehong Shen, Yuang Wang, Hujun Bao, and Xiaowei Zhou.
\newblock {LoFTR}: Detector-free local feature matching with transformers.
\newblock In \emph{IEEE/CVF Conference on Computer Vision and Pattern
  Recognition (CVPR)}, pages 8922--8931, 2021.

\bibitem[Umeyama(1991)]{umeyama1991least}
Shinji Umeyama.
\newblock Least-squares estimation of transformation parameters between two
  point patterns.
\newblock \emph{IEEE Transactions on Pattern Analysis and Machine
  Intelligence}, 13\penalty0 (4):\penalty0 376--380, 1991.

\bibitem[Yang et~al.(2024)Yang, Kang, Huang, Zhao, Xu, Feng, and
  Zhao]{yang2024depth}
Lihe Yang, Bingyi Kang, Zilong Huang, Zhen Zhao, Xiaogang Xu, Jiashi Feng, and
  Hengshuang Zhao.
\newblock Depth anything {V2}.
\newblock In \emph{Advances in Neural Information Processing Systems
  (NeurIPS)}, 2024.

\end{thebibliography}
}
\end{document}